\documentclass{article}

\usepackage[preprint, nonatbib]{arxiv}

\usepackage[utf8]{inputenc} 
\usepackage[T1]{fontenc}    
\usepackage{hyperref}       
\usepackage{url}            
\usepackage{booktabs}       
\usepackage{amsfonts}       
\usepackage{nicefrac}       
\usepackage{microtype}      
\usepackage{multirow}
\usepackage[table]{xcolor}
\usepackage{colortbl}
\usepackage{pifont}
\usepackage{siunitx}
\usepackage{pdfpages}
\usepackage{makecell}
\usepackage{graphicx}
\usepackage{longtable}
\usepackage{float}
\usepackage{tcolorbox}
\usepackage{caption}
\usepackage{placeins}
\title{Towards Autonomous Scientific Intelligence}

\author{%
\parbox{\textwidth}{%
    \centering
    \textbf{Siqi Zhang}\textsuperscript{1}\quad
    \textbf{Xiaohong Liu}\textsuperscript{1,2}\quad
    \textbf{Zongbo Han}\textsuperscript{1}\quad
    \textbf{Yong Li}\textsuperscript{3,4}\quad \\
    \textbf{Jiangning Song}\textsuperscript{5}\quad
    \textbf{Guangyu Wang}\textsuperscript{1,\textdagger}
}
\\[1em]
\textsuperscript{1}State Key Laboratory of Networking and Switching Technology, Beijing University of Posts and Telecommunications, Beijing, China\\
\textsuperscript{2}Institute of Medical Artificial Intelligence, South China Hospital, Medical School, Shenzhen University, Shenzhen, China\\
\textsuperscript{3}Beijing National Research Center for Information Science and Technology (BNRist), Tsinghua University, 100084, Beijing, China\\
\textsuperscript{4}Department of Electronic Engineering, Tsinghua University, Beijing, China\\
\textsuperscript{5}Biomedicine Discovery Institute and Department of Biochemistry and Molecular Biology, Monash University, Melbourne, VIC 3800, Australia\\[1em]
\textsuperscript{\textdagger}Corresponding author: guangyu.wang24@gmail.com
}

\begin{document}

\maketitle

\begin{abstract}

Scientific research seeks to uncover the underlying principles governing the natural world through observation, reasoning, hypothesis generation and empirical validation. Although artificial intelligence (AI) has substantially advanced scientific modelling, prediction and exploration, existing systems remain largely focused on predefined tasks and problem spaces, with limited capacity for open-ended scientific discovery. We argue that realizing the full potential of AI for Science (AI4S) requires advances in intelligence itself, towards greater generality, scientific capabilities approaching or surpassing human expertise, and increasing autonomy. To this end, we introduce Autonomous Scientific Intelligence (ASI) as a research paradigm for advancing the intelligence required for autonomous scientific discovery. We characterize scientific intelligence in terms of its competence, generality and autonomy, and propose levels of scientific autonomy based on the progressively expanding scope of scientific exploration, from predefined research tasks to the autonomous exploration of solution, hypothesis and question spaces. We further discuss emerging technological approaches that may support progress towards this vision. We also outline the potential of ASI to address fundamental challenges in biomedicine, and examine its scientific and ethical implications. Ultimately, we envision the co-evolution of scientific knowledge and scientific intelligence, expanding the frontiers of human knowledge.

\end{abstract}

\noindent\textbf{Keywords:} Autonomous Scientific Intelligence, AI for Science, Scientific Discovery

\section*{Summary}

The fundamental objective of science is to discover the underlying principles governing the natural world. Throughout history, scientific research has evolved through empirical, theoretical, computational and data-intensive paradigms, each expanding the ways in which knowledge is acquired, represented and validated\cite{tolle2011fourth}. Artificial intelligence (AI) is now driving a further  transformation towards a fifth paradigm of scientific research through AI for Science (AI4S), which seeks to expand the scope and capabilities of scientific inquiry through advances in AI. We argue that realizing the full potential of AI4S requires advances in intelligence itself. Understanding complex biological systems, for example, which are multiscale, dynamic and partially observable, demands scientific capabilities beyond those of current task-oriented AI systems.Realizing more autonomous and open-ended scientific discovery calls for AI systems with greater generality and scientific capabilities that approach or surpass human expertise. Yet assessing progress towards this goal requires a clearer understanding of what constitutes scientific intelligence and how its capabilities can be characterized and measured. To this end, we introduce Autonomous Scientific Intelligence (ASI) for advancing the intelligence required for autonomous scientific discovery. In this Perspective, we characterize scientific intelligence, propose levels of autonomy of scientific intelligence based on the expanding scope of scientific exploration, and discuss the associated scientific and ethical challenges. 

\section{The evolution of scientific research paradigms}

Science seeks to understand the natural world by discovering its underlying principles and developing explanations that can be tested against evidence. Historically, scientific research has progressed through four major paradigms: empirical science, which derives scientific knowledge from observation and experimentation; theoretical science, which formulates explanatory principles and mathematical laws; computational science, which investigates complex systems through computational modelling and numerical simulation; and data-intensive science, which enables knowledge discovery through the systematic analysis of large-scale datasets.

Recent advances in artificial intelligence (AI) are driving what has been described as a fifth paradigm of scientific research, commonly referred to as AI for Science (AI4S)\cite{ioannidis20245th}. Advances in AI have enabled new approaches to learning complex scientific representations, modelling natural and engineered systems, and exploring vast scientific search spaces. Landmark examples include AlphaFold\cite{senior2020improved}, which predicts protein structures from amino acid sequences. Together, these advances demonstrate the potential of AI to address scientific problems that are difficult to tackle using conventional computational approaches. More recently, advances in foundation models and agentic AI have extended AI4S beyond domain-specific prediction and modelling towards broader scientific reasoning and discovery. Emerging systems, such as Co-Scientist\cite{gottweis2026accelerating} and Robin\cite{ghareeb2026multi}, leverage foundation models and agentic architectures to support scientific hypothesis generation, research planning, computational experimentation and paper writting. These developments indicate an expanding role for AI in science, from solving scientific problems to determining how they should be investigated.

\begin{figure}[]
\centering
    \includegraphics[width=\linewidth, trim=30pt 160pt 30pt 20pt, clip]{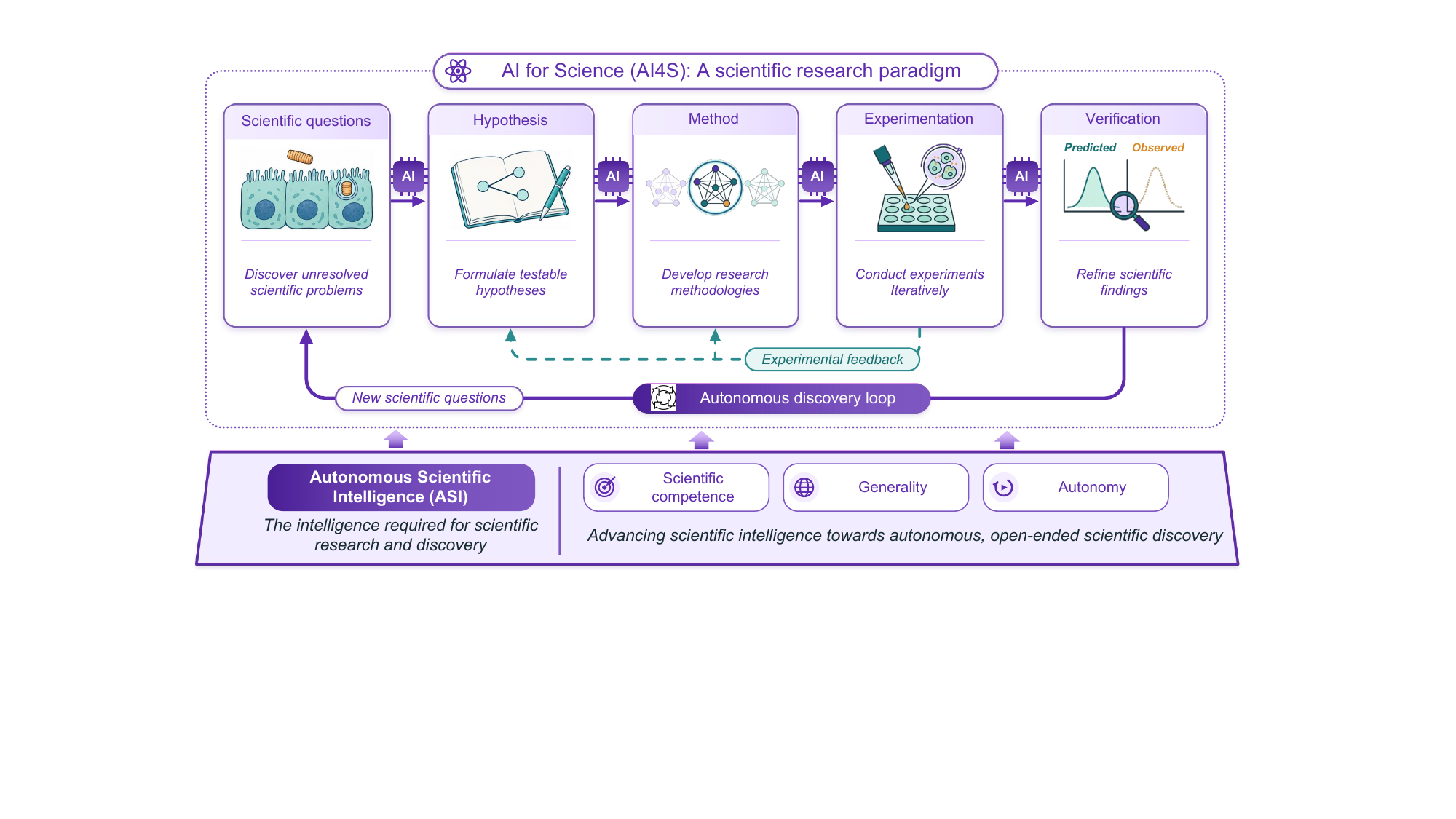}
    \caption{The AI for Science (AI4S) paradigm and Autonomous Scientific Intelligence (ASI) as its intelligence foundation for open-ended scientific discovery}
    \label{fig:fig1}
\end{figure}

Nevertheless, the intelligence required for open-ended scientific discovery remains substantially more demanding than that required for many predefined scientific tasks. Addressing these challenges calls for advances in intelligence itself, towards expert-level scientific competence, broader generality across scientific problems and the capacity to generate and validate new knowledge. We envision Autonomous Scientific Intelligence (ASI) as a research paradigm for advancing such capabilities, enabling AI systems to autonomously identify important scientific questions, generate and investigate novel hypotheses, develop appropriate research methods, and validate emerging discoveries through scientific evidence (Fig.~\ref{fig:fig1}).

\begin{figure}[]
\centering
    \includegraphics[width=\linewidth, trim=30pt 110pt 30pt 20pt, clip]{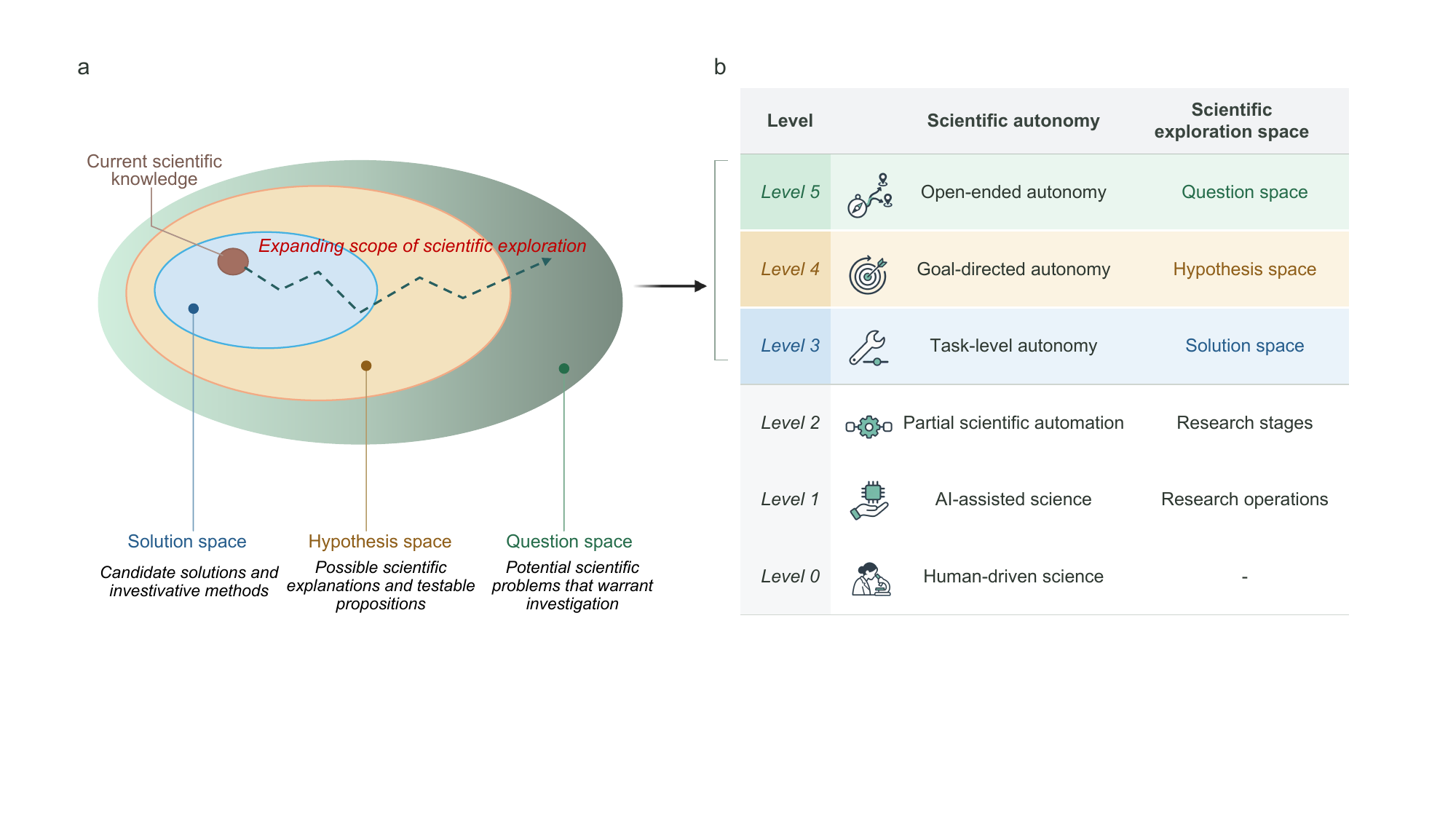}
    \caption{Levels of autonomy for ASI and corresponding exploration spaces}
    \label{fig:fig2}
\end{figure}

\section{Scientific capabilities of ASI and levels of autonomy}

We consider scientific intelligence in terms of the depth of its capabilities, their generality across research problems, and the extent to which they can be exercised autonomously. Unlike well-defined problems with predefined objectives and search spaces, scientific discovery often requires the exploration and continual reformulation of questions, hypotheses and methods. We therefore distinguish three interrelated spaces of scientific exploration: the solution space, encompassing candidate solutions and investigative methods; the hypothesis space, encompassing possible scientific explanations and testable propositions; and the question space, encompassing potential scientific problems that warrant investigation (Fig.~\ref{fig:fig2}a). Inspired by the classification of driving automation\cite{on2021taxonomy}, we propose six levels of scientific autonomy, characterized by the progressively expanding scope of autonomous scientific decisions (Fig.~\ref{fig:fig2}b). Rather than being defined by specific AI architectures, these levels reflect the transition from assisting scientific operations to autonomously exploring and reshaping the spaces of scientific inquiry.

\textit{Level 0} represents human-driven science. At this level, scientific knowledge generation remains entirely dependent on human intellectual agency. Scientists formulate research questions, develop hypotheses, design experiments, collect and interpret data, and derive scientific conclusions. Although scientific instruments and computational tools may be used to support observations and measurements, they do not assume independent roles in research decision-making such as Darwin’s systematic observations and synthesis of biological evidence. Scientific exploration therefore remains dependent on human knowledge, expertise and creativity.

\textit{Level 1} represents AI-assisted science, where AI systems support specific research operations, such as data processing, literature retrieval and computational analysis, while humans retain responsibility for scientific decisions. Machine learning and deep learning have substantially enhanced the capacity to extract and represent scientific information from complex data. A representative example is AlphaFold2\cite{jumper2021highly}, a deep learning-based tool for automated computational structure prediction for specified protein sequences, substantially accelerating structural investigation. At this level, AI primarily functions as a specialized scientific instrument, augmenting individual research operations without independently undertaking broader stages of scientific inquiry.

\textit{Level 2} represents partial scientific automation, in which AI systems can independently execute one or more well-defined stages of the scientific discovery process, but rely on humans to coordinate the overall research workflow. These systems typically receive predefined research objectives, input data or experimental conditions and autonomously generate task-specific outputs. A representative example is AutoBA\cite{zhou2024ai}, an AI agent for multi-omic data analysis. Given predefined datasets and analysis objectives, AutoBA can independently organize and execute multi-step bioinformatics workflows. Advances in deep learning, and foundation models have further enabled the automation of scientific prediction, knowledge extraction, computational simulation and experimental procedures. Despite their increasingly sophisticated predictive and generative capabilities, these systems primarily execute externally specified methodologies rather than autonomously developing research strategies. Moreover, predictive accuracy does not necessarily translate into scientific understanding or generate new scientific knowledge.

\textit{Level 3} represents task-level autonomy, where AI systems can can autonomously explore the solution space to address externally specified scientific problems. Rather than following predetermined procedures, these systems can reason about alternative solutions, select or develop appropriate methodologies, and evaluate their performance to identify suitable solutions. Recent advances in foundation models and agentic AI enable the integration of reasoning, planning, tool use and execution\cite{boiko2023autonomous}. Empirical Research Assistance (ERA)\cite{aygun2026ai} has demonstrated the capacity of AI agents to autonomously develop and refine scientific software against specified evaluation objectives. However, the scientific problems, broader hypothesis spaces and criteria for evaluating solutions remain predominantly human-defined.

\textit{Level 4} represents goal-directed autonomy, in which scientific autonomy extends from the solution space to the hypothesis space. Beyond developing methods to solve predefined scientific problems, AI systems can autonomously formulate, investigate and refine scientific hypotheses conduct experimentation, with humans primarily providing initial objectives. Co-Scientist\cite{gottweis2026accelerating}, a multi-agent AI system for scientific discovery, integrates hypothesis generation, critical evaluation and iterative refinement to explore candidate explanations under human-defined research objectives, with experiments conducted by human researchers. At this level, a major challenge is to enable AI systems to explore hypothesis spaces beyond existing knowledge, actively acquire discriminative evidence and reliably revise scientific explanations in response to unexpected findings.

Finally, \textit{Level 5} represents open-ended autonomy, in which scientific autonomy further extends to the question space. Beyond investigating externally specified scientific problems, AI systems can autonomously determine what to investigate by identifying and exploring scientific questions of potential significance. Sustaining such open-ended scientific inquiry requires long-horizon reasoning, continual learning, the ability to anticipate the evolution of complex scientific systems, and active interaction with scientific environments. Scientific world models may support the exploration of the question space by anticipating previously unexplored phenomena and internally simulating system dynamics and the consequences of potential interventions\cite{on2021taxonomy}. Automated experimental platforms in turn, in turn, may enable AI systems to accelerate exploration in the physical world through scalable experimentation, active evidence acquisition and empirical validation\cite{zhou2024ai}. Furthermore, AI-for-AI (AI4AI) mechanisms may enable these systems to autonomously develop and refine models and research methodologies, continually expanding their capacity to investigate previously inaccessible scientific problems. Together, these capabilities would enable scientific intelligence to autonomously advance both scientific knowledge and its own capacity for discovery. As AI systems acquire greater autonomy in shaping scientific research, a fundamental ethical question emerges: how can we advance autonomous scientific intelligence while preserving our humanity and the human values that give scientific inquiry its purpose?

\section{Limitations and ethical considerations}

Despite its promise, ASI raises fundamental scientific, societal and ethical challenges. First, the increasing concentration of frontier AI capabilities within a small number of well-resourced organizations may limit the broader scientific community’s ability to develop, access and independently evaluate advanced scientific intelligence. Open scientific models, shared research infrastructure and responsible resource sharing are essential to fostering an inclusive research ecosystem. Second, biases in scientific data, existing knowledge and model representations may propagate through autonomous scientific inquiry, potentially reinforcing prevailing explanations and narrowing the diversity of scientific exploration. Robust data curation, provenance tracking and uncertainty quantification are therefore essential. Third, as AI accelerates the generation of scientific hypotheses and findings, their evaluation and validation may become increasingly resource-intensive, shifting the bottleneck of scientific discovery from knowledge generation to verification. Scientific value is often delayed and difficult to quantify. Computationally plausible findings do not necessarily translate into reproducible or independently verified discoveries, highlighting the need for scalable and rigorous evaluation frameworks. Finally, increasing scientific autonomy raises ethical concerns regarding experimental safety, dual-use risks, data privacy and accountability. As AI systems acquire greater autonomy in determining what to investigate, preserving human agency in shaping scientific priorities and ensuring alignment with human values becomes particularly important. Ultimately, realizing ASI requires more than advancing computational capabilities. Its development must be grounded in scientific openness and responsible governance, ensuring that increasingly autonomous scientific intelligence advances knowledge for the benefit of humanity.

\section{Concluding thoughts}

We envision that advances in ASI, coupled with human scientific expertise, could open new avenues for addressing scientific problems that have long remained intractable.

Biomedicine represents a particularly promising domain, given the multiscale, dynamic and interconnected nature of biological systems. For example, current classifications of human diseases largely reflect our existing understanding of their clinical manifestations and biological mechanisms. ASI could accelerate the discovery of distinct mechanisms underlying the same diagnosis, as well as shared mechanisms across seemingly unrelated diseases, potentially reshaping how human diseases are defined and treated. Beyond developing therapies for predefined disease categories, ASI could enable the discovery and development of therapeutics tailored to the underlying biology of individual patients, bringing us closer to the vision of truly personalized medicine.

More broadly, the pursuit of ASI represents an opportunity to advance both science and intelligence. As scientific inquiry increasingly drives the development of AI itself, advances in intelligence may, in turn, expand the frontiers of scientific discovery. We envision a future in which human scientists and increasingly capable AI systems complement one another, extending our collective capacity to understand the natural world and address fundamental scientific challenges for the benefit of humanity.

\section*{Declaration of competing interest}

The authors declare that they have no known competing financial interests or personal relationships that could have appeared to influence the work reported in this paper.

\bibliographystyle{plain}
\bibliography{arxiv}

@article{tolle2011fourth,
  title={The fourth paradigm: data-intensive scientific discovery [point of view]},
  author={Tolle, Kristin M and Tansley, D Stewart W and Hey, Anthony JG},
  journal={Proceedings of the IEEE},
  volume={99},
  number={8},
  pages={1334--1337},
  year={2011},
  publisher={IEEE}
}

@article{ioannidis20245th,
  title={The 5th paradigm: AI-driven scientific discovery},
  author={Ioannidis, Yannis},
  journal={Communications of the ACM},
  volume={67},
  number={12},
  pages={5--5},
  year={2024},
  publisher={ACM, New York, NY, USA}
}

@article{senior2020improved,
  title={Improved protein structure prediction using potentials from deep learning},
  author={Senior, Andrew W and Evans, Richard and Jumper, John and Kirkpatrick, James and Sifre, Laurent and Green, Tim and Qin, Chongli and {\v{Z}}{\'\i}dek, Augustin and Nelson, Alexander WR and Bridgland, Alex and others},
  journal={Nature},
  volume={577},
  number={7792},
  pages={706--710},
  year={2020},
  publisher={Nature Publishing Group UK, London}
}

@article{gottweis2026accelerating,
  title={Accelerating scientific discovery with Co-Scientist},
  author={Gottweis, Juraj and Weng, Wei-Hung and Daryin, Alexander and Tu, Tao and Sirkovic, Petar and Myaskovsky, Artiom and Glowaty, Grzegorz and Weissenberger, Felix and Orlandi, Alessio and Popovici, Dan and others},
  journal={Nature},
  pages={1--3},
  year={2026},
  publisher={Nature Publishing Group UK, London}
}

@article{ghareeb2026multi,
  title={A multi-agent system for automating scientific discovery},
  author={Ghareeb, Ali E and Chang, Benjamin and Mitchener, Ludovico and Yiu, Angela and Szostkiewicz, Caralyn J and Shved, Dmytro and Gyimesi, Gavin J and Laurent, Jon M and Wright, Samantha M and Razzak, Muhammed T and others},
  journal={Nature},
  volume={655},
  number={8122},
  pages={497--505},
  year={2026},
  publisher={Nature Publishing Group UK, London}
}

@book{on2021taxonomy,
  title={Taxonomy and definitions for terms related to driving automation systems for on-road motor vehicles},
  author={On-Road Automated Driving (ORAD) Committee},
  year={2021},
  publisher={SAE international}
}

@article{jumper2021highly,
  title={Highly accurate protein structure prediction with AlphaFold},
  author={Jumper, John and Evans, Richard and Pritzel, Alexander and Green, Tim and Figurnov, Michael and Ronneberger, Olaf and Tunyasuvunakool, Kathryn and Bates, Russ and {\v{Z}}{\'\i}dek, Augustin and Potapenko, Anna and others},
  journal={nature},
  volume={596},
  number={7873},
  pages={583--589},
  year={2021},
  publisher={Nature Publishing Group UK, London}
}

@article{zhou2024ai,
  title={An AI agent for fully automated multi-omic analyses},
  author={Zhou, Juexiao and Zhang, Bin and Li, Guowei and Chen, Xiuying and Li, Haoyang and Xu, Xiaopeng and Chen, Siyuan and He, Wenjia and Xu, Chencheng and Liu, Liwei and others},
  journal={Advanced Science},
  volume={11},
  number={44},
  pages={2407094},
  year={2024},
  publisher={Wiley Online Library}
}

@article{boiko2023autonomous,
  title={Autonomous chemical research with large language models},
  author={Boiko, Daniil A and MacKnight, Robert and Kline, Ben and Gomes, Gabe},
  journal={Nature},
  volume={624},
  number={7992},
  pages={570--578},
  year={2023},
  publisher={Nature Publishing Group UK, London}
}

@article{aygun2026ai,
  title={An AI system to help scientists write expert-level empirical software},
  author={Ayg{\"u}n, Eser and Belyaeva, Anastasiya and Comanici, Gheorghe and Coram, Marc and Cui, Hao and Garrison, Jake and Johnston, Renee and Kast, Anton and McLean, Cory Y and Norgaard, Peter and others},
  journal={Nature},
  pages={1--3},
  year={2026},
  publisher={Nature Publishing Group UK, London}
}

\end{document}